\documentclass[3p,times,preprint]{elsarticle}

\usepackage{ecrc}

\volume{00}

\firstpage{1}

\journalname{Neurocomputing}

\runauth{}

\CopyrightLine{2024}{Published by Elsevier Ltd.}

\usepackage{amssymb}

\usepackage[figuresright]{rotating}
\usepackage{comment}
\usepackage[hang,tight]{subfigure}
\usepackage{amsmath}
\usepackage{bm}
\usepackage{booktabs}
\usepackage{multirow}

\usepackage{algorithm}
\usepackage{color}
\usepackage{caption}

\usepackage{float}
\usepackage{array} 

\usepackage{tabularx}
\usepackage{multirow}
\usepackage{epstopdf}
\usepackage{algorithm}
\usepackage{algorithmic}
\usepackage{enumitem}
\usepackage{footnote}
\usepackage{hyperref}
\usepackage{booktabs} 
\newcommand{\modelname}{CHGNN}

\usepackage[x11names]{xcolor}
\usepackage{hyperref}
\hypersetup{
  colorlinks=true,
  citecolor=Violet,
  linkcolor=Red,
  urlcolor=Magenta}

\definecolor{burntorange}{rgb}{0.8, 0.33, 0.0}
\definecolor{bluegray}{rgb}{0.0, 0.58, 0.71}

\begin{document}

\begin{frontmatter}


\dochead{}



\title{Context-Aware Hierarchical GNN with Temporal-Decay Graph Diffusion for Dynamic Graph Anomaly Detection}

\author[label1]{Chunjing Xiao}
\ead{xiaocj@henu.edu.cn}

\author[label1]{Yunshu Zhang}
\ead{yunshu@henu.edu.cn}

\author[label1]{Haoyuan Wang}
\ead{why17596237262@henu.edu.cn}

\author[label1]{Fei Xie}
\ead{xiefei@henu.edu.cn}


\author[label1]{Jin Zhang\corref{cor1}} 
\cortext[cor1]{Corresponding author.}
\ead{zhangjin@henu.edu.cn}

\author[label2]{Chong Tang\corref{cor1}} 
\ead{chong.tang@bristol.ac.uk}

\author[label3]{Ying Ma}
\ead{y.ma@hit.edu.cn}







\address[label1]{Henan Key Laboratory of Big Data Analysis and Processing, Henan University, Kaifeng 475004, China}
\address[label2]{School of Engineering Mathematics and Technology, University of Bristol, Bristol, BS8 1TW, UK}
\address[label3]{Faculty of Computing, Harbin Institute of Technology, Harbin 150006, China}




\begin{abstract}

Dynamic graph anomaly detection is crucial for identifying abnormal interactions in a wide range of real-world systems, such as social media, e-commerce, and cybersecurity. 
Existing methods commonly encode graph snapshots independently and subsequently aggregate their temporal representations, limiting their ability to preserve temporally relevant long-range evidence while explicitly capturing fine-grained structural evolution across snapshots. Moreover, directly extending the historical observation window may introduce irrelevant information and excessive computational cost.
To address these challenges, we propose CHGNN, a Context-Aware Hierarchical Graph Neural Network that jointly captures long- and short-term dependencies for edge-level anomaly detection in dynamic graphs. 
For long-term modeling, CHGNN employs a temporal-decay graph diffusion strategy that assigns larger sampling budgets to recent snapshots and smaller budgets to distant ones, and then connects the sampled subgraphs through shared target nodes to construct a compact global graph. This design enables efficient cross-temporal information propagation while suppressing less relevant historical information. For short-term modeling, a context-aware hierarchical aggregation mechanism treats adjacent snapshots as contextual environments to encode fine-grained structural transitions, while attention-based propagation on the global graph captures long-term structural evolution. A learnable feature-wise gating module subsequently integrates the complementary short- and long-term representations for anomaly scoring. 
Experiments on five benchmark datasets against twelve representative baselines under three anomaly ratios show that CHGNN achieves the highest mean AUC across all evaluated settings. Ablation and sensitivity analyses further confirm its effectiveness and robustness.

\end{abstract}




\end{frontmatter}



\section{Introduction}

Dynamic graphs have become a fundamental data structure for representing time-evolving interactions in real-world systems. Unlike static graphs that only describe fixed pairwise relations, dynamic graphs explicitly encode when interactions occur and how network structures evolve over time~\cite{rossetti2018community, battaglia2018relational}.
Such temporal dynamics arise in a wide range of application domains, including social networks~\cite{wang2019influence}, business networks~\cite{zheng2020clustering}, and cybersecurity~\cite{gao2020hincti}. Therefore, dynamic graph mining has attracted increasing attention for modeling and understanding systems whose nodes and edges continuously change over time.

Anomaly detection is a fundamental task in dynamic graph analysis, aiming to identify nodes, edges, or subgraphs that significantly deviate from predominant network patterns~\cite{ranshous2015anomaly, Xiao2025TripleAD}. Among these settings, anomalous edge detection is particularly valuable because abnormal interactions often indicate suspicious relationships, fraudulent activities, or security threats in real-world systems~\cite{ekle2024anomaly, Xiao2024MotifCounterfactual}. For example, in an e-commerce user--item network, anomalous edges may correspond to abnormal purchasing or clicking behaviors generated by fraudulent users. Detecting such abnormal transaction records is crucial for maintaining platform integrity and security~\cite{aggarwal2011outlier, Xiao2024CAGAD}. Motivated by these applications, we focus on edge-level anomaly detection in discrete-time dynamic graphs, where the objective is to assign an anomaly score to each observed edge according to its structural and temporal consistency with historical graph evolution.

\begin{figure}[t]
\centering
\includegraphics[width=0.8\linewidth]{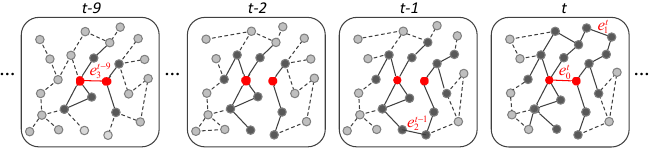}
\caption{An example illustrating the necessity of capturing both short- and long-term dependencies for dynamic graph anomaly detection. Accurately determining the anomalous status of $e_0^t$ requires leveraging recent interactions, e.g., $e_1^t$ and $e_2^{t-1}$, as well as distant activations, e.g., $e_3^{t-9}$.}
\vspace{-0.3cm}
\label{fig:PointStrategy}
\end{figure}

To accurately identify anomalous edges in dynamic graphs, historical context should be considered, because an edge that appears plausible in an isolated snapshot may become suspicious when examined against its temporal evolution. Previous studies have investigated temporal evolution~\cite{ekle2024anomaly}, structural--temporal subgraphs~\cite{cai2021structural}, long-term dependencies~\cite{fu2025long}, and higher-order temporal structures~\cite{lv2025hybrid} for dynamic graph anomaly detection. 
In this context, we distinguish short-term structural changes, which describe local interaction variations across temporally adjacent snapshots, from long-term temporal dependencies, which capture historical connectivity and structural consistency accumulated over a broader observation window. Figure~\ref{fig:PointStrategy} illustrates the need to consider both temporal scales for determining the anomalous status of a target edge $e_0^t$ at timestamp $t$.
Following prior dynamic graph anomaly detection studies~\cite{ekle2024anomaly,guo2023regraphgan}, a target edge is more likely to be anomalous when its endpoint nodes remain weakly connected or structurally distant across current and historical snapshots. Hence, a single snapshot provides only partial evidence: recent interactions, such as $e_1^t$ and $e_2^{t-1}$, reveal short-term local changes, while the earlier interaction $e_3^{t-9}$ provides complementary evidence about longer-term connectivity. Jointly modeling these two temporal scales therefore provides a more reliable basis for dynamic edge anomaly detection.

Given the crucial role of historical context, considerable efforts have been devoted to history-aware dynamic graph anomaly detection. Existing methods, including AddGraph~\cite{zheng2019addgraph}, StrGNN~\cite{cai2021structural}, TADDY~\cite{liu2021anomaly}, and FALCON~\cite{chen2024fine}, typically encode the structural information of individual graph snapshots and subsequently model temporal dependencies using recurrent or attention-based mechanisms. Despite their different designs, these methods generally follow a snapshot-wise modeling paradigm, in which individual snapshots are encoded separately and their representations are subsequently aggregated over time. This paradigm may overlook sparse long-range historical evidence and fine-grained structural interactions across adjacent snapshots, giving rise to two key challenges.

\noindent\textit{Challenge 1}: Long-term dependency modeling is constrained by a trade-off between temporal relevance and scalability. Determining whether a target edge is anomalous often requires evidence from an extended historical period. However, the relevance of historical neighborhoods generally decreases as their temporal distance from the target timestamp increases. Naively enlarging the receptive field across many snapshots may introduce substantial noise from semantically drifted or weakly related remote neighbors, while also incurring high computational cost. Conversely, compressing a long history into a fixed-size temporal representation may weaken sparse yet critical long-range signals. Although TADDY~\cite{liu2021anomaly} models spatiotemporal dependencies through a transformer-based architecture and FALCON~\cite{chen2024fine} improves temporal modeling through fine-grained sampling and attention alignment, preserving informative long-range evidence while controlling historical noise and computational cost remains challenging.

\noindent\textit{Challenge 2}: Edge anomalies are often characterized by cross-snapshot evolution patterns that cannot be fully captured by snapshot-wise encoding followed by simple temporal aggregation. Many anomalous edges are not evident in any individual snapshot, but become distinguishable through structural transitions across adjacent timestamps. As summarized in the dynamic graph anomaly detection literature~\cite{ekle2024anomaly}, many existing methods independently encode graph snapshots and subsequently aggregate their temporal representations. RegraphGAN~\cite{guo2023regraphgan}, for example, enhances dynamic edge anomaly detection through graph-aware adversarial learning, but its representations are still primarily derived from snapshot-level graph structures. Such pipelines lack explicit modeling of fine-grained contextual interactions between consecutive snapshots. In addition, the most informative temporal scope is often edge-dependent: some anomalies are dominated by short-term perturbations, whereas others require long-term behavioral consistency. Consequently, uniform aggregation mechanisms, such as summation, GRUs, or attention over snapshot embeddings, may struggle to effectively integrate short- and long-term signals for edge-level anomaly detection.

To address the above challenges, we propose a Context-aware Hierarchical Graph Neural Network (\modelname) for dynamic graph anomaly detection. Different from conventional snapshot-wise modeling methods, \modelname\ jointly captures temporally relevant long-range evidence and fine-grained cross-snapshot evolution patterns. Specifically, to alleviate the temporal relevance and scalability trade-off, \modelname\ constructs a compact global graph via temporal-decay graph diffusion. Motivated by the temporal decay property of dynamic interactions, it assigns larger sampling budgets to snapshots closer to the target time and gradually reduces the budgets for distant snapshots, thereby emphasizing reliable recent contexts while retaining sparse long-range historical cues. The sampled subgraphs are then connected through shared target nodes across timestamps, forming a compact cross-temporal structure that enables efficient long-range information propagation without densely processing all historical snapshots.

To model evolution-driven anomalies, \modelname\ further introduces a context-aware hierarchical aggregation mechanism. At the subgraph layer, temporally adjacent snapshots are treated as contextual environments, allowing node representations to capture short-term structural transitions with relative-time encoding. At the global-graph layer, attention-based message passing is performed over the constructed global graph to encode long-term structural evolution. 
Finally, short-term and long-term edge embeddings are integrated through a learnable feature-wise gating mechanism, enabling \modelname\ to combine complementary temporal evidence and produce more expressive representations for dynamic graph anomaly detection. To summarize, our main contributions are as follows:
\begin{itemize}[itemsep=0.25ex, parsep=0pt, partopsep=0pt]
    \item We propose \modelname, a context-aware hierarchical GNN for dynamic graph anomaly detection, which explicitly addresses the temporal relevance and scalability trade-off and the difficulty of modeling cross-snapshot evolution patterns.
    \item We devise a temporal-decay-based graph diffusion scheme to construct a compact global graph by adaptively allocating sampling budgets across timestamps, enabling efficient long-range information propagation while suppressing irrelevant historical noise.

    \item We design a context-aware hierarchical aggregation framework that jointly captures short-term cross-snapshot transitions and long-term structural evolution to integrate multi-scale temporal evidence for edge-level anomaly detection. Extensive experiments demonstrate that \modelname\ achieves generally superior performance.

\end{itemize}

The remainder of this paper is organized as follows. Section~\ref{sec:related} reviews related work on dynamic graph anomaly detection and dynamic graph representation learning. Section~\ref{sec:problem} formulates the dynamic graph anomaly detection problem. Section~\ref{sec:method} presents the proposed \modelname\ framework. Section~\ref{sec:experiment} reports the experimental results and analysis. Finally, Section~\ref{sec:conclusion} concludes the paper and discusses future work.

\section{Related Work}
\label{sec:related}

This section reviews the studies most relevant to the proposed \modelname\ from two perspectives: anomaly detection on dynamic graphs and dynamic graph representation learning. We focus on how existing methods model graph structural dependencies and temporal evolution, and further discuss their limitations in preserving long-range historical evidence and capturing fine-grained cross-snapshot transitions for edge-level anomaly detection.

\subsection{Anomaly Detection on Dynamic Graphs}

Dynamic graph anomaly detection aims to identify nodes, edges, or subgraphs whose structural or temporal behaviors deviate significantly from historical interaction patterns. Existing approaches can be broadly divided into shallow streaming methods and deep representation-learning methods.
Early methods primarily relied on shallow detection mechanisms. GOutlier~\cite{aggarwal2011outlier} pioneers this direction by proposing a structural connectivity model for outlier detection in graph streams, augmented with dynamic network partitioning to maintain behavioral profiles. 
HNRL~\cite{wang2022heterogeneous} advances heterogeneous network representation learning to improve node classification in low-dimensional spaces.
CAD~\cite{sricharan2014localizing} introduces an anomaly monitoring metric that jointly captures structural evolution and edge weight dynamics. CM-Sketch~\cite{ranshous2016scalable} integrates local topological features and historical behavior patterns for scalable detection. StreamSpot~\cite{manzoor2016fast} develops a specialized similarity metric for heterogeneous graph comparison, coupled with centroid-based clustering of streaming behaviors. Spotlight~\cite{eswaran2018spotlight} proposes randomized sketching techniques to enhance the separation between normal and anomalous instances in feature space.
These methods enable efficient anomaly monitoring in graph streams, mainly through handcrafted structural statistics, sketches, or similarity measures.

Another line of work explores deep learning-based techniques for anomaly detection. NetWalk~\cite{yu2018netwalk} utilizes a random walk-based encoder combined with a clique-based objective function and dynamic clustering for scoring edge anomalies. AddGraph~\cite{zheng2019addgraph} proposes an end-to-end neural architecture that jointly captures spatial and temporal dependencies, using GCNs~\cite{kipf2016semi} for structural encoding and a GRU-attention module to model dynamic graph evolution. HVGRAE~\cite{yang2020h} introduces a hierarchical variational framework that combines graph autoencoders with recurrent neural networks for edge-level anomaly detection. StrGNN~\cite{cai2021structural} extracts $h$-hop enclosing subgraphs and applies stacked GCN-GRU layers to learn spatiotemporal representations. TADDY~\cite{liu2021anomaly} proposes a unified framework that explicitly models spatial and temporal dependencies via a dedicated transformation network. SAD~\cite{tian2023sad} introduces a semi-supervised framework incorporating a temporal memory bank and pseudo-label contrastive learning tailored to dynamic anomaly detection. TAAD~\cite{liu2025taad} introduces a time-aware adversarial framework that learns transferable temporal representations through adversarial optimization between a feature extractor and a temporal discriminator. ConDGAD~\cite{xia2025condgad} utilizes contrastive learning with multi-view augmentations to enhance dynamic anomaly detection. AET~\cite{wang2025attribute} presents a transformer-based model for non-attributed dynamic graphs, integrating spatiotemporal encoding with link prediction pre-training. EL-DGAD~\cite{chen2025semi} addresses label scarcity by proposing a semi-supervised framework that combines transformer encoding, ego-context classification, and contrastive learning to better capture temporal structures and improve generalization.

These deep dynamic graph anomaly detection methods have improved structural-temporal modeling, but many still rely on snapshot-wise encoding followed by temporal aggregation. This paradigm may overlook sparse long-range evidence and fine-grained cross-snapshot interactions, making it difficult to flexibly combine short- and long-term information for different target edges.

\subsection{Dynamic Graph Representation Learning}

Dynamic graph representation learning aims to learn low-dimensional representations that preserve graph structures while capturing their temporal evolution across snapshots~\cite{khoshraftar2024survey, Li2024ConGNN}.
Early methods such as DeepWalk~\cite{perozzi2014deepwalk}, LINE~\cite{tang2015line}, and Node2Vec~\cite{grover2016node2vec} borrow ideas from word embedding models by generating vertex sequences via random walks and optimizing neighborhood-preserving objectives.
These methods establish important foundations for structure-preserving graph embedding, but are primarily developed for static graph settings.

Subsequent deep models extend graph representation learning to dynamic settings by introducing recurrent, attention-based, and temporally activated architectures~\cite{duan2023multi, jin2025memory}.
Dyngraph2vec~\cite{goyal2020dyngraph2vec} introduces a deep architecture combining dense and recurrent layers to model temporal dynamics in evolving graphs. DySAT~\cite{sankar2020dysat} further proposes a self-attention-based framework that simultaneously captures structural neighborhoods and temporal dependencies for dynamic graph representation learning. R-GraphSAGE~\cite{yao2024recurrent} extends GraphSAGE~\cite{hamilton2017inductive} with recurrent units to jointly model structural and temporal information in an inductive and lightweight architecture. SiGNN~\cite{chen2025signn} integrates Spiking Neural Networks with Graph Neural Networks through a Temporal Activation mechanism, enabling expressive and efficient multiscale temporal representation learning on dynamic graphs.

These methods provide effective tools for representing evolving graph structures, but they are mainly designed for general dynamic graph representation tasks rather than edge-level anomaly detection. Consequently, they do not explicitly address how to preserve temporally relevant long-range evidence, capture fine-grained structural transitions across adjacent snapshots, and integrate complementary short- and long-term information for target-edge anomaly detection.

\section{Problem Formulation}
\label{sec:problem}

\begin{table}[t]
\centering
\vspace{-3 mm}
\caption{Summary of major notations.}
\label{tab:notation}
\resizebox{0.48\textwidth}{!}{
\begin{tabular}{ll}
\toprule
Notation & Description \\
\midrule
$\mathcal{G}^t=(\mathcal{V}^t,\mathcal{E}^t)$ & Dynamic graph snapshot at timestamp $t$ \\
$\mathbf{A}^{(t)}$ & Adjacency matrix of snapshot $t$ \\
$\mathbf{D}^{(t)}$ & Degree matrix of snapshot $t$ \\
$\tau$ & Temporal window size \\
$\gamma$ & Temporal decay coefficient \\
$C$ & Number of contextual environments \\
$\bar{\mathbf{z}}_{v,c}^t$ & Pre-aggregation node representation \\
$\hat{\mathbf{z}}_{v,c}^t$ & Post-aggregation node representation \\
$\mathbf{S}_t^{\mathrm{PPR}}$ & Temporal-decay PPR diffusion matrix \\
$\mathbf{e}_s^t$ & Short-term edge embedding \\
$\mathbf{e}_l^t$ & Long-term edge embedding \\
$\mathbf{g}$ & Shared learnable gating vector \\
$\theta$ & Subgraph sampling threshold \\
$\Delta=\{\delta_c\}_{c=1}^{C}$ & Set of temporal offsets for contextual environments \\
$\delta_c$ & Temporal offset of the $c$-th contextual environment \\
\bottomrule
\end{tabular}
}
\end{table}

In this paper, we model a dynamic graph as a graph stream represented by a series of discrete snapshots. For clarity, Table~\ref{tab:notation} summarizes the major symbols.
The definition of dynamic graphs is given as follows:

\noindent \textbf{Definition 1. Dynamic Graphs.} Considering a dynamic graph with a maximum timestamp of $T$, a graph stream is represented by $\mathbb{G} = \{\mathcal{G}^t\}_{t=1}^T$, where each \(\mathcal{G}^t = (\mathcal{V}^t, \mathcal{E}^t)\) is the snapshot at timestamp \(t\). Here, \(\mathcal{V}^t\) is the node set at timestamp \(t\), and \(\mathcal{E}^t\) is the edge set at timestamp \(t\). An edge \(e_{i,j}^t = (v_i^t, v_j^t) \in \mathcal{E}^t\) indicates that there is a connection between nodes \(v_i^t\) and \(v_j^t\) at timestamp \(t\), where \(v_i^t, v_j^t \in \mathcal{V}^t\). We use \(n^t = |\mathcal{V}^t|\) and \(m^t = |\mathcal{E}^t|\) to denote the number of nodes and edges on the timestamp \(t\), respectively. A binary adjacency matrix \(A^t \in \mathbb{R}^{n^t \times n^t}\) is used to denote \(\mathcal{G}^t\), where \(A_{i,j}^t = 1\) if there is a link between the nodes $v^i$ and $v^j$ at timestamp \(t\), otherwise $A_{i,j}^t = 0$.

The goal of this paper is to detect the anomalous edges at each timestamp. According to the aforementioned notation, we formalize anomaly detection in dynamic graphs as a scoring problem.

\noindent \textbf{Definition 2. Anomaly detection in dynamic graphs.} Given a dynamic graph \(\mathbb{G} = \{\mathcal{G}^t\}_{t=1}^T\), where each \(\mathcal{G}^t = (\mathcal{V}^t, \mathcal{E}^t)\), for each \(e_{i,j}^t \in \mathcal{E}^t\), the goal of anomaly detection is to compute the anomaly score \(f(e_{i,j}^t)\), where \(f(\cdot)\) is a learnable anomaly score function. The anomaly score indicates the abnormality degree of the edge, where a larger score \(f(e_{i,j}^t)\) indicates a higher anomalous probability of $e_{i,j}^t$.

\section{Method}
\label{sec:method}

\begin{figure*}[t]
  \centering
  \includegraphics[width=\linewidth]{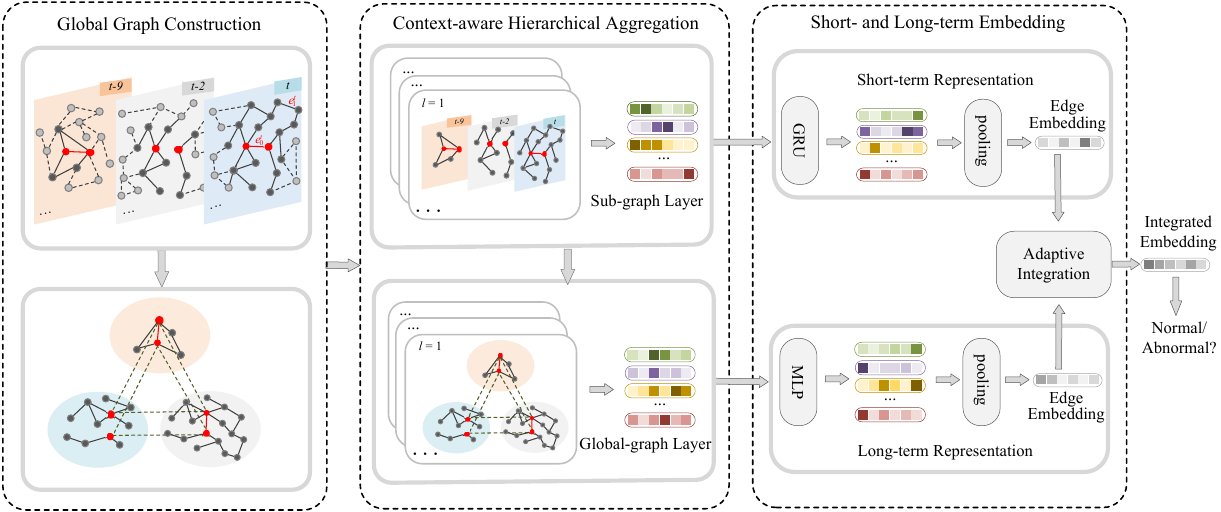}
  \caption{Overview of our proposed~\modelname. The temporal-decay-based graph construction method is first employed to transform the dynamic graph into a global graph. Then, the context-aware hierarchical aggregation mechanism is applied to the global graph, where subgraph-level aggregation is performed within each subgraph, and global-level aggregation is conducted over the entire graph. Subsequently, the outputs from both levels are fed into a GRU and an MLP to compute short-term and long-term representations, respectively. 
  Finally, these representations are fused through a learnable gated mechanism into a unified embedding for anomaly detection.}
  \label{fig:framework}
\end{figure*}

As illustrated in Figure~\ref{fig:framework}, \modelname\ consists of four key components, which jointly model short-term contextual interactions and long-term temporal evolution in dynamic graphs through hierarchical aggregation over temporally correlated snapshots.
(1) \textit{Temporal-Decay-Based Global Graph Construction} adaptively samples different numbers of nodes at different timestamps to construct time-specific subgraphs, and then links shared target nodes across these subgraphs to form a unified global graph. This global structure facilitates long-range information propagation to target edges, yielding more informative representations. Meanwhile, the temporal-decay sampling policy emphasizes temporally closer and more informative neighborhoods, thereby reducing computational overhead and suppressing noise introduced by semantically irrelevant historical nodes.
(2) \textit{Context-Aware Hierarchical Aggregation} employs a two-level aggregation scheme to jointly model contextual semantics and temporal dependencies on the global graph. Specifically, the subgraph-level aggregation captures short-term evolving patterns by incorporating temporal context from adjacent snapshots, whereas the global-level aggregation integrates the subgraph-level outputs to encode long-term temporal evolution.
(3) \textit{Short- and Long-Term Embedding} derives short-term and long-term representations for each target edge and then integrates them into a unified embedding via a learnable feature-wise gating mechanism.
(4) \textit{Anomaly Detection} constructs negative samples to simulate anomalous edges and trains the model to distinguish anomalous patterns from normal behaviors.

\subsection{Temporal-Decay-Based Global Graph Construction}

Since the informative cues for identifying edge anomalies are often embedded in the local neighborhood around the target edge~\cite{xi2025identifying}, subgraph-based representation learning has been widely adopted in dynamic graph anomaly detection. For example, StrGNN~\cite{cai2021structural} extracts structural-temporal enclosing subgraphs to learn edge representations, while RegraphGAN~\cite{guo2023regraphgan} uses graph-aware representations to improve dynamic edge anomaly detection. Nevertheless, directly extending sampling schemes developed for static graphs to dynamic settings is suboptimal, i.e., it neglects the time-varying influence of historical neighbors and exacerbates the temporal relevance--scalability dilemma. In particular, uniformly sampling comparable neighborhood sizes across all snapshots can either ($i$) introduce substantial noise from semantically drifted remote history and incur prohibitive computation, or ($ii$) discard sparse yet crucial long-range signals when the sampling budget is restricted~\cite{liu2021anomaly, chen2024fine}. 
To address this issue, we design a temporal-decay-based subgraph sampling strategy based on the intuition that historical relevance decreases with temporal distance. 
Specifically, the strategy allocates larger sampling budgets to temporally proximate snapshots and progressively reduces the number of sampled nodes from distant snapshots, thereby preserving reliable recent contexts while retaining sparse long-range historical cues.
The sampled subgraphs are then connected via shared target nodes to construct a compact yet expressive global graph, which enables efficient cross-temporal information propagation without densely processing all historical snapshots and helps suppress irrelevant historical noise.
Here, historical noise refers to weakly related remote interactions caused by temporal drift, which are mitigated through temporal downweighting and sparse sampling of distant snapshots.

Concretely, we present a temporal-decay-based subgraph sampling on each historical graph snapshot, i.e., snapshots further from the current time are sampled with fewer nodes. This strategy reduces computational overhead and mitigates noise introduced by irrelevant historical data. 
Subsequently, we link the common target nodes across sampled subgraphs to construct a global graph. This global structure facilitates effective message propagation across different snapshots, allowing target nodes to aggregate information from further temporal contexts. As a result, the final representations preserve long-range temporal dependencies and form a comprehensive view of structural evolution.


\noindent\textbf{Subgraph Sampling}. 
We propose a temporal-decay-based graph diffusion algorithm to sample nodes. 
Traditional graph diffusion methods assess node connectivity strength by simulating information propagation over graph structures~\cite{gasteiger2019diffusion, hassani2020contrastive}.
These diffusion-based strategies are well suited to identifying key substructures in static graphs~\cite{Xiao2025GCLAD}. However, in dynamic graph contexts, the influence of nodes decreases with increasing time intervals. To address this, we introduce a time-decaying factor to improve the diffusion process, constructing a time-decaying function where the weight of neighboring nodes decreases with the temporal gap between snapshots. This time-constrained diffusion process captures important long-term information while ensuring that fewer nodes are sampled as time progresses, thus forming a subgraph extraction method that balances efficiency and accuracy.


Specifically, given the adjacency matrix $\mathbf{A} \in \mathbb{R}^{n \times n}$ of a static graph, the graph diffusion matrix $\mathbf{S} \in \mathbb{R}^{n \times n}$ is defined as follows: 
\begin{equation}
\mathbf{S} = \sum_{k=0}^{\infty} \theta_k \mathbf{T}^k,
\label{eq:4.1}
\end{equation}
where $\mathbf{T} \in \mathbb{R}^{n \times n}$ is a generalized transition matrix, and $\theta_k$ denotes the diffusion weight assigned to the $k$-step transition, balancing local and global structural information. To ensure convergence, we require that $\sum_{k=0}^{\infty} \theta_k = 1$ with $\theta_k \in [0,1]$, and the eigenvalues $\lambda_i$ of $\mathbf{T}$ must be bounded, i.e., $\lambda_i \in [0,1]$. The different choices of $\mathbf{T}$ and the diffusion-weight sequence $\{\theta_k\}_{k=0}^{\infty}$ lead to different types of graph diffusion. Our method employs Personalized PageRank (PPR) for graph diffusion, whose core idea is to quantify the importance of nodes through random walks while strengthening local neighborhood relationships. For static graphs, PPR sets $\mathbf{T} = \mathbf{A}\mathbf{D}^{-1}$ and $\theta_k = \alpha(1-\alpha)^k$, where $\mathbf{D} \in \mathbb{R}^{n \times n}$ is the degree matrix. The diffusion matrix is computed as: 
\begin{equation}
\mathbf{S}^{\text{PPR}} = \alpha \left(\mathbf{I}_n - (1-\alpha) \mathbf{D}^{-1/2} \mathbf{A} \mathbf{D}^{-1/2}\right)^{-1},
\label{eq:4.2}
\end{equation}
where $\alpha \in (0,1)$ is the teleportation probability controlling the return probability of random walks, and $\mathbf{I}_n$ is the identity matrix. 
In practice, we do not explicitly compute the matrix inverse in Eq.~\eqref{eq:4.2}. Instead, we approximate the PPR diffusion by truncated power iteration~\cite{andersen2006local}, which avoids the expensive inverse operation.

For dynamic graph scenarios, to capture temporal evolution, the module introduces an exponential time-decay factor to adjust the diffusion matrix by incorporating temporal information:
\begin{equation}
\mathbf{S}_{\mathrm{t}}^{\mathrm{PPR}} = \sum_{i=t-\tau+1}^{t} \alpha \cdot \mathrm{diag}(e^{-\gamma \Delta t^{(i)}}) \cdot \left(\mathbf{I}_{n} - (1-\alpha) (\mathbf{D}^{(i)})^{-1/2} \mathbf{A}^{(i)} (\mathbf{D}^{(i)})^{-1/2}\right)^{-1},
\label{eq:4.3}
\end{equation}
where $\mathbf{S}_{\mathrm{t}}^{\mathrm{PPR}}$ denotes the temporally decayed PPR diffusion matrix aggregated over the historical time window ending at timestamp $t$, $\tau$ denotes the length of the historical time window, measured by the number of snapshots, $\mathbf{A}^{(i)}$ and $\mathbf{D}^{(i)}$ denote the adjacency matrix and degree matrix of snapshot $i$, respectively, $\Delta t^i = t_{\text{current}} - t^i$ represents the time interval between snapshot $i$ and the current timestamp $t$, and $\gamma > 0$ is a hyperparameter controlling the temporal decay intensity.

Here, $\mathrm{diag}(e^{-\gamma \Delta t^{(i)}})$ is a snapshot-level temporal reweighting matrix with dimension $n \times n$. Since $\Delta t^{(i)}$ is shared by all nodes in snapshot $i$, this matrix is equivalent to $e^{-\gamma \Delta t^{(i)}}\mathbf{I}_n$, rather than a node-level or edge-level decay operator. Its role is to scale the overall contribution of the PPR diffusion matrix of snapshot $i$ according to temporal proximity, without altering the internal diffusion structure within that snapshot. Consequently, temporally distant snapshots are assigned smaller weights, which reduces the influence of less relevant historical information and improves the stability of subgraph sampling as the temporal window size $\tau$ increases.

Given the diffusion matrix $\mathbf{S}$, its $i$-th row $\mathbf{s}_{v_i}$ represents the connectivity between the node $v_i$ and other nodes. 
The global importance of a target edge is quantified by computing the sum of diffusion vectors from its two end nodes $v_1$ and $v_2$:
\begin{equation}
\mathbf{s}_{e_{12}} = \mathbf{s}_{v_1} + \mathbf{s}_{v_2}.
\label{eq:4.5}
\end{equation}
Based on this measure, we can select contextual nodes whose connectivity with the target edge exceeds a predefined sampling threshold $\theta$ to form important substructures, thereby enhancing the effectiveness of subgraph sampling. 
Since the scores are computed under the temporal-decay weighting scheme, node selection is mainly guided by temporally relevant affinities rather than uniformly accumulated historical scores.

\noindent\textbf{Global Graph Construction.} 
After extracting subgraphs from each historical snapshot based on the temporal-decay strategy, we construct a global graph by connecting the target nodes across different snapshots. The global graph has two key advantages: 1) The temporal-decay subgraph sampling strategy ensures that the global graph size is manageable, improving computational efficiency while effectively reducing irrelevant noise in distant snapshots; 2) The cross-temporal and spatial connection mechanism allows node information from distant snapshots to be integrated into target node representations via message passing, thereby enhancing the model's ability to capture long-term dependencies.

In particular, for the target node pairs $(v_a^{i}, v_b^{i})$ in subgraph $\widehat{\mathcal{G}}^i$ and $(v_a^{j}, v_b^{j})$ in subgraph $\widehat{\mathcal{G}}^j$, taken from any two timestamps in the sequence of sampled subgraph $\{\widehat{\mathcal{G}}^{t-{\tau}+1}, ... , \widehat{\mathcal{G}}^t\}$, edges are added between the corresponding target nodes. An edge is added between $v_a^{i}$ and $v_a^{j}$, as well as between $v_b^{i}$ and $v_b^{j}$. 
In this way, we construct a global graph $\widehat{\mathcal{G}}$ by explicitly linking substructures from different timestamps in the dynamic graph through their common target nodes. Each sampled subgraph $\widehat{\mathcal{G}}^{i}$ is regarded as a component of $\widehat{\mathcal{G}}$, while target nodes from different timestamps are treated as timestamp-specific node instances connected by cross-temporal links. 
Such cross-temporal links preserve node co-occurrence patterns across sampled snapshots, because nodes that repeatedly appear around the same target edge can exchange information through the constructed global graph.
Algorithm~\ref{alg:global_graph} summarizes the temporal-decay-based global graph construction procedure.

 \begin{algorithm}
\caption{{Temporal-Decay-Based Global Graph Construction}}
\label{alg:global_graph}
\small
\begin{algorithmic}[1]

\REQUIRE Dynamic graph snapshots
$\{\mathcal{G}^{i}\}_{i=1}^{T}$;
target edge $e^{t}=(v_1,v_2)$;
hyperparameters $\tau$, $\alpha$, $\gamma$, $\theta$, and $L$

\ENSURE Compact global graph $\widehat{\mathcal{G}}$

\STATE $t_{\tau}\leftarrow\max(1,t-\tau+1)$

\FOR{$i=t_{\tau},\ldots,t$}

    \STATE Compute $\mathbf{s}_{v_1}^{(i)}$ and $\mathbf{s}_{v_2}^{(i)}$
     on $\mathcal{G}^{i}$ using $L$-step temporal-decay PPR

    \STATE $\mathbf{s}_{e_{12}}^{(i)}
    \leftarrow
    \mathbf{s}_{v_1}^{(i)}
    +
    \mathbf{s}_{v_2}^{(i)}$

    \STATE $\widehat{\mathcal{V}}_{e}^{(i)}
    \leftarrow
    \{v\in\mathcal{V}^{i}
    \mid
    \mathbf{s}_{e_{12}}^{(i)}(v)>\theta\}
    \cup\{v_1,v_2\}$

    \STATE $\widehat{\mathcal{G}}^{i}
    \leftarrow
    \mathcal{G}^{i}
    [\widehat{\mathcal{V}}_{e}^{(i)}]$

\ENDFOR

\STATE Connect the corresponding instances of $v_1$ and $v_2$
across the sampled subgraphs to obtain $\widehat{\mathcal{G}}$

\STATE \textbf{return} $\widehat{\mathcal{G}}$

\end{algorithmic}
\end{algorithm}

\subsection{Context-Aware Hierarchical Aggregation}
\label{sec:replaceObservation}

Given the constructed global graph, we propose a context-aware hierarchical aggregation strategy to enhance both short-term and long-term representations. It consists of two core components: the subgraph layer and the global graph layer. The subgraph layer encodes the spatial structural relationships within individual subgraphs by considering the contextual environment, which focuses on local information and recent variations around the nodes to efficiently extract short-term representations. Building upon this, the global graph layer models temporal dependencies by integrating long-range information from the global graph, which captures long-term associations and evolutionary patterns among nodes to strengthen long-term representational capabilities. This hierarchical design effectively integrates the dynamic changes of local structures and the evolutionary characteristics of global topology, significantly enhancing the model's ability to learn complex spatiotemporal patterns.

\noindent\textbf{Subgraph Layer.}
To capture the spatial-structural information of the nodes, we propose a context-aware subgraph-layer aggregation method. This layer introduces temporally adjacent snapshots as contextual environments during the embedding computation to model short-term dynamic evolution patterns.

Specifically, we assume that the representation of the target node $v$ is influenced by $C$ latent environments, which are inferred from the topological structure and feature distribution of its local neighborhood.
In our implementation, these latent environments are instantiated as different temporal contexts. Each environment $c$ is associated with a temporal offset $\delta_c$ and captures contextual information from the adjacent snapshot at timestamp $t+\delta_c$. Let $\Delta={\delta_c}_{c=1}^{C}$ denote the set of temporal offsets, where $\delta_c<0$ indicates a preceding snapshot and $\delta_c>0$ indicates a succeeding snapshot. Since both preceding and succeeding snapshots can be used as contextual environments, this design is applied under an offline dynamic graph anomaly detection setting, where adjacent snapshots within the observation window are available during representation learning.
To extract multi-environment node representations, we first project the node features $\mathbf{x}_v^{t+\delta_c} \in \mathbb{R}^d$ into $C$ distinct subspaces, where each subspace corresponds to a specific contextual environment. The context-aware representation of node $v$ under the $c$-th environment at timestamp $t$ is computed as:
\begin{equation}
\bar{\mathbf{z}}_{v,c}^t
=
\sigma
\left(
\mathbf{W}_c^T
\left(
\mathbf{x}_v^{t+\delta_c}
\oplus
\text{RTE}(\delta_c)
\right)
+
\mathbf{b}_c
\right),
\label{eq:4.6}
\end{equation}
where $\mathbf{W}_c \in \mathbb{R}^{d \times d'}$ and $\mathbf{b}_c \in \mathbb{R}^{d'}$ are learnable parameters, $\mathbf{x}_v^{t+\delta_c}$ denotes the feature of node $v$ in the contextual snapshot with temporal offset $\delta_c$, $\text{RTE}(\delta_c)$ is the relative time encoding function, $d'$ denotes the dimension of $\bar{\mathbf{z}}_{v,c}^t$, $\sigma(\cdot)$ is an activation function (e.g., Sigmoid), and $\oplus$ denotes element-wise addition.

To model the relative importance of different contextual environments for each node pair, we apply a multi-channel convolution equipped with an environment-wise spatiotemporal reweighting mechanism. Let $\bar{\mathbf{z}}_{v,c}^t$ denote the pre-aggregation representation of node $v$ under the $c$-th environment at timestamp $t$. The aggregation operation under the $c$-th contextual environment is defined as follows:
\begin{equation}
\hat{\mathbf{z}}_{v,c}^t
=
\bar{\mathbf{z}}_{v,c}^t
+
\sum_{u \in \mathcal{N}^{t+\delta_c}(v)}
A_{(u,v),c}^t
\bar{\mathbf{z}}_{u,c}^t,
\label{eq:4.7}
\end{equation}
where $\mathcal{N}^{t+\delta_c}(v)$ denotes the neighbor set of node $v$ at timestamp $t+\delta_c$, and $\hat{\mathbf{z}}_{v,c}^t$ represents the updated node embedding. 
The offset $\delta_c$ determines which adjacent snapshot is used as the contextual environment. For example, $\delta_c=-1$ indicates the previous snapshot, whereas $\delta_c=1$ indicates the next snapshot. Intuitively, different latent environments capture heterogeneous temporal interaction patterns across adjacent snapshots, enabling the model to distinguish stable interactions from rapidly evolving short-term behaviors. The coefficient $A_{(u,v),c}^t$ measures the relative contribution of the $c$-th contextual environment for the node pair $(u,v)$, and is computed as:
\begin{equation}
A_{(u,v),c}^t =
\frac{
\exp \left( (\bar{\mathbf{z}}_{u,c}^t)^T \bar{\mathbf{z}}_{v,c}^t \right)
}{
\sum_{c'=1}^{C}
\exp \left( (\bar{\mathbf{z}}_{u,c'}^t)^T \bar{\mathbf{z}}_{v,c'}^t \right)
},
\label{eq:4.8}
\end{equation}
where $c'\in\{1,\ldots,C\}$ denotes the summation index over the contextual environments in the normalization term.

Finally, the embeddings from the $C$ different environments are concatenated to obtain the final node representation:
\begin{equation}
\mathbf{z}_v^t =
\text{Concat}\left(
\hat{\mathbf{z}}_{v,1}^t,
\hat{\mathbf{z}}_{v,2}^t,
\ldots,
\hat{\mathbf{z}}_{v,C}^t
\right),
\label{eq:4.9}
\end{equation}
where $\text{Concat}(\cdot)$ denotes the vector concatenation operation, and $\mathbf{z}_v^t$ represents the final node embedding vector. This representation enables the model to effectively integrate multi-environment contextual information while capturing both spatial and temporal dependencies across different environments.

\noindent\textbf{Global-graph Layer.} 
To more effectively capture long-term temporal dependencies, we perform message propagation and aggregation operations on the global graph to compute long-term representations. Considering the temporal evolution characteristics of adjacent nodes in the global graph,  we introduce a temporal encoding mechanism to incorporate temporal information into the outputs of the subgraph layer for representation computation. This approach explicitly models temporal dynamics, enhancing the expressive power of long-term representations.

Instead of using absolute positional encoding as in ~\cite{vaswani2017attention}, we adopt a relative encoding scheme optimized for dynamic graphs. Relative temporal information is defined as the difference between the timestamp  $t'$ of the target edge and the current timestamp $t$. The encoding function is formulated as a linear mapping:
\begin{equation}
\mathbf{x}_{\text{temp}}(v^t) = \text{linear}(\|t - t'\|),
\label{eq:4.10}
\end{equation}
where $\|\cdot\|$ denotes the relative time computation function and $\text{linear}(\cdot)$ represents a learnable linear transformation.

The relative temporal encoding is then integrated into node representations and combined with the output of the subgraph layer to construct the final node representation:
\begin{equation}
\hat{\mathbf{h}}_v^t = \mathbf{x}_{\text{temp}}(v^t) + \mathbf{z}_v^t,
\label{eq:4.11}
\end{equation}
where $\mathbf{z}_v^t$ denotes the output of the subgraph layer.

To model long-term patterns in dynamic graphs, we employ graph attention networks~\cite{velickovic2017graph} to assign different weights to neighbor nodes based on similarity of features through an attention mechanism. The attention coefficient between node $v$ and its neighbor $u$ is computed as:
\begin{equation}
\alpha_{uv} = \frac{\exp\left(\sigma\left(\mathbf{a}^T [\mathbf{W}_1 \hat{\mathbf{h}}_v^t \| \mathbf{W}_1 \hat{\mathbf{h}}_u^t]\right)\right)}{\sum_{k \in \mathcal{N}(v)} \exp\left(\sigma\left(\mathbf{a}^T [\mathbf{W}_1 \hat{\mathbf{h}}_v^t \| \mathbf{W}_1 \hat{\mathbf{h}}_k^t]\right)\right)},
\label{eq:4.12}
\end{equation}
where $\sigma(\cdot)$ denotes the LeakyReLU activation function, $\|$ represents vector concatenation, $\mathcal{N}(v)$ is the neighbor set of node $v$, and $\mathbf{a}$ and $\mathbf{W}_1$ are learnable weight parameters.

Based on the computed attention coefficients, the information can be effectively propagated and aggregated on the global graph. Correspondingly, the final node representation is calculated as:
\begin{equation} 
\mathbf{h}_v^t = \sigma\left(\frac{1}{M}\sum_{m=1}^M \sum_{u \in \mathcal{N}(v)} \alpha_{uv}^m \mathbf{W}_2^m \hat{\mathbf{h}}_u^t\right),
\label{eq:4.13.1}
\end{equation}
where $\alpha_{uv}^m$ denotes the attention coefficient between nodes $u$ and $v$ in the $m$-th attention head, $M$ denotes the number of attention heads, and $\mathbf{W}_2^m$ represents the learnable weight parameters associated with the $m$-th attention head.

This hierarchical approach effectively models both short- and long-term dependencies, enhancing the model's capability to capture evolving dynamic structural patterns over time.

\subsection{Short- and Long-Term Embedding} 
\label{subSecRepresentation}
Based on the outputs of the subgraph and global graph layers in the hierarchical architecture, we further extract both short- and long-term representations of target edges. Then, we employ a gating mechanism to integrate these representations as a final edge representation, which serves as the basis for anomaly detection.

\noindent\textbf{Short-Term Representation.} To effectively capture short-term dynamic changes of nodes, we employ GRUs~\cite{chung2014empirical} to encode information from neighboring snapshots for each node based on the output of the subgraph layer. Specifically, we define a short-term temporal window of length $\omega$, where the structural characteristics obtained by subgraph convolution within this window are represented as $\{\mathbf{z}^i\}_{i=t-\omega}^t$, with $\mathbf{z}^i \in \mathbb{R}^{N_i \times d}$, where $N_i$ denotes the number of nodes in the selected subgraph at timestamp $i$.

The GRU is then used to model these temporal dependencies, the computation process of which is defined as:
\begin{align}
\mathbf{P}^t &= \sigma(\mathbf{W}_P \mathbf{z}^t + \mathbf{U}_P \mathbf{z}^{t-1} + \mathbf{b}_P), \label{eq:4.13.2} \\
\mathbf{R}^t &= \sigma(\mathbf{W}_R \mathbf{z}^t + \mathbf{U}_R \mathbf{z}^{t-1} + \mathbf{b}_R), \label{eq:4.14} \\
\bar{\mathbf{z}}^t &= \tanh(\mathbf{W}_z \mathbf{z}^t + \mathbf{U}_z (\mathbf{R}^t \circ \mathbf{z}^{t-1})), \label{eq:4.15} \\
\hat{\mathbf{z}}^t &= \mathbf{P}^t \circ \mathbf{z}^{t-1} + (1 - \mathbf{P}^t) \circ \bar{\mathbf{z}}^t, \label{eq:4.16}
\end{align}
where $\circ$ denotes the element-wise Hadamard product, $\mathbf{P}^t$ is the update gate controlling the output, $\mathbf{R}^t$ is the reset gate balancing current input with historical memory, $\bar{\mathbf{z}}^t$ denotes the candidate hidden state, and $\hat{\mathbf{z}}^t$ denotes the updated hidden state at timestamp $t$, and parameters $\mathbf{W}$, $\mathbf{U}$, and $\mathbf{b}$ are trainable weights. The GRU processes the ordered sequence of subgraph embeddings timestep by timestep, passing the hidden state from previous snapshots to later snapshots, thereby explicitly modeling sequential dependencies in short-term graph evolution.

To generate representations for target edges, we further transform subgraph embeddings $\hat{\mathbf{z}}^t$ into edge embedding vectors $\mathbf{e}_s^t$ through a pooling operation. 
Following the mean-pooling strategy used in TADDY~\cite{liu2021anomaly} and contrastive graph anomaly detection~\cite{liu2021anomaly2}, we adopt the mean pooling function defined as:
\begin{equation}
\mathbf{e}_s^t = \text{pooling}(\hat{\mathbf{z}}^t) = \frac{1}{N_t} \sum_{k=1}^{N_t} (\hat{\mathbf{z}}^t)_k, \label{eq:4.17}
\end{equation}
where $(\hat{\mathbf{z}}^t)_k$ denotes the $k$-th row of $\hat{\mathbf{z}}^t$ corresponding to the embedding vector of the $k$-th node, and $N_t$ represents the total number of nodes in the graph at timestamp $t$. 
We adopt mean pooling due to its computational efficiency and stable aggregation behavior for dynamic graphs with varying neighborhood sizes. Compared with more complex pooling strategies, mean pooling introduces fewer additional parameters and helps improve representation robustness in large-scale dynamic graph settings.

\noindent\textbf{Long-Term Representation.} 
To effectively capture long-term temporal dependencies, we employ a mean-pooling method to aggregate the outputs of the global graph layer, constructing long-term edge representations. 
Concretely, we first transform the global node representations $\mathbf{h}^t$ through an MLP to obtain $\hat{\mathbf{h}}^t = \mathrm{MLP}(\mathbf{h}^t)$, and then apply mean pooling to generate the long-term target edge embedding $\mathbf{e}_l^t$. 
This process can be expressed as:
\begin{equation}
\mathbf{e}_l^t 
= \mathrm{pooling}(\hat{\mathbf{h}}^t) 
= \frac{1}{N_t} \sum_{k=1}^{N_t} (\hat{\mathbf{h}}^t)_k,
\label{eq:4.18}
\end{equation}
where $(\hat{\mathbf{h}}^t)_k$ represents the $k$-th row of $\hat{\mathbf{h}}^t$, corresponding to the embedding vector of the $k$-th node, and $N_t$ denotes the total number of nodes in the graph at timestamp $t$.

\noindent\textbf{Representation Integration.} 
To obtain the final representation of the target edge, we employ a learnable feature-wise gating mechanism~\cite{hu2021compare} to integrate both short- and long-term representations.
Specifically, the short-term edge embedding $\mathbf{e}_s^t$ and the long-term edge embedding $\mathbf{e}_l^t$ are derived from the local subgraph context and the global graph context, respectively, and thus provide complementary temporal evidence for the target edge.
The final edge representation $\mathbf{e}^t$ is computed as:
\begin{equation}
\mathbf{e}^t = \sigma(\mathbf{g}) \odot \mathbf{e}_s^t + (1 - \sigma(\mathbf{g})) \odot \mathbf{e}_l^t,
\label{eq:4.19}
\end{equation}
where $\mathbf{g}$ is a shared learnable gating vector that balances the contribution between short- and long-term information in a dimension-wise manner, $\sigma(\cdot)$ denotes the sigmoid function that constrains the gate values to the range $[0,1]$, and $\odot$ represents element-wise multiplication.
Since $\mathbf{e}_s^t$ and $\mathbf{e}_l^t$ are computed for each target edge, the integrated representation $\mathbf{e}^t$ remains target-edge-dependent and is then used for anomaly detection.

Having the learned edge embeddings, we further design a neural anomaly scorer to output a scalar anomaly value for each edge. 
Since ground-truth anomaly labels are typically unavailable during training, we follow prior studies~\cite{liu2021anomaly, chen2024fine} and construct pseudo-anomalous edges via negative sampling~\cite{cai2021structural,Xiao2023CFAD}. 
The scorer is optimized using observed (positive) edges and sampled (negative) edges.
Specifically, at each timestamp $t$, we collect a subgraph containing $m^t$ observed edges and then draw the same number of candidate non-edges as negatives. To avoid false negatives, candidate pairs that appear as normal edges at any training timestamp are discarded and re-sampled until valid negative edges are obtained. 
These sampled negative edges are treated as pseudo-anomalous examples, enabling the scorer to learn discriminative boundaries between observed normal interactions and structurally unlikely anomalous interactions.

Given embeddings of positive and negative edges, we adopt a lightweight feed-forward network with a sigmoid output to produce anomaly scores:
\begin{equation}
f(e)=\operatorname{Sigmoid}\!\left(\mathbf{z}(e)\mathbf{w}_S+b_S\right),
\end{equation}
where $f(e)$ denotes the anomaly score of edge $e$, $\mathbf{z}(e)$ is its embedding, and $\mathbf{w}_S\in\mathbb{R}^{d}$ and $b_S\in\mathbb{R}$ are trainable parameters.

We train the entire model end-to-end using the binary cross-entropy objective, assigning label $0$ to positive (normal) edges and label $1$ to negative (anomalous) edges. For a training snapshot $\mathcal{G}^t=(\mathcal{V}^t,\mathcal{E}^t)$ with $m^t$ observed edges, the loss is formulated as
\begin{equation}
\mathcal{L}=-\sum_{i=1}^{m^{t}}\Big[\log\!\big(1-f(e_i)\big)+\log\!\big(f(e'_i)\big)\Big],
\end{equation}
where $e_i\in\mathcal{E}^t$ is an observed edge and $e'_i\in\mathcal{E}_n^t$ is its corresponding negative edge from the negative distribution.
Algorithm~\ref{alg:chgnn} summarizes the end-to-end training procedure of CHGNN.
Here, $\Theta$ denotes the set of all trainable model parameters.

\begin{algorithm}
\caption{Training Procedure of \modelname}
\label{alg:chgnn}
\small
\begin{algorithmic}[1]

\REQUIRE Dynamic graph snapshots
$\{\mathcal{G}^{t}\}_{t=1}^{T}$;
training timestamps $\mathcal{T}_{\mathrm{tr}}$;
hyperparameters $\tau$, $\omega$, $\gamma$, $\alpha$, $\theta$,
$C$, $\Delta$, and $L$;
model parameters $\Theta$

\ENSURE Optimized model parameters $\Theta^{*}$

\FOR{each training epoch}
    \FOR{$t \in \mathcal{T}_{\mathrm{tr}}$}

        \STATE Sample valid negative edges $\mathcal{E}_{n}^{t}$ and construct
        $\mathcal{Q}^{t}=\mathcal{E}^{t}\cup\mathcal{E}_{n}^{t}$,
        with $y(e^{t})=\mathbb{I}[e^{t}\in\mathcal{E}_{n}^{t}]$

        \STATE $t_{\tau}\leftarrow\max(1,t-\tau+1)$,
        \quad
        $t_{\omega}\leftarrow\max(t_{\tau},t-\omega+1)$

        \FOR{$e^{t}\in\mathcal{Q}^{t}$}

            \STATE Construct $\widehat{\mathcal{G}}$ for $e^{t}$ using
            Algorithm~\ref{alg:global_graph}, and perform hierarchical
            aggregation to obtain
            $\{\mathbf{z}^{i}\}_{i=t_{\tau}}^{t}$ and $\mathbf{h}^{t}$

            \STATE Compute short- and long-term embeddings:
            $\mathbf{e}_{s}^{t}
            \leftarrow
            \mathrm{Pool}\!\left(
            \mathrm{GRU}(\{\mathbf{z}^{i}\}_{i=t_{\omega}}^{t})
            \right)$,
            \quad
            $\mathbf{e}_{l}^{t}
            \leftarrow
            \mathrm{Pool}\!\left(
            \mathrm{MLP}(\mathbf{h}^{t})
            \right)$

            \STATE Fuse the embeddings:
            $\mathbf{e}^{t}
            \leftarrow
            \sigma(\mathbf{g})\odot\mathbf{e}_{s}^{t}
            +
            \bigl(1-\sigma(\mathbf{g})\bigr)\odot\mathbf{e}_{l}^{t}$

            \STATE Compute the anomaly score $f(e^{t})$ from $\mathbf{e}^{t}$

        \ENDFOR

        \STATE Compute the binary cross-entropy loss $\mathcal{L}$
        over $\mathcal{Q}^{t}$ and update
        $\Theta\leftarrow
        \mathrm{AdamW}(\Theta,\nabla_{\Theta}\mathcal{L})$

    \ENDFOR
\ENDFOR

\STATE $\Theta^{*}\leftarrow\Theta$
\STATE \textbf{return} $\Theta^{*}$

\end{algorithmic}
\end{algorithm}

\subsection {Complexity Analysis}

We analyze the computational complexity of the proposed \modelname\ framework from the perspectives of temporal-decay diffusion computation and hierarchical graph aggregation. Let $|E|$ denote the average number of edges in each original snapshot within the temporal window, $|E_s|$ denote the total number of edges in the sampled subgraphs, $|E_g|$ denote the number of edges in the constructed global graph, $d$ denote the embedding dimension, $C$ denote the number of contextual environments, and $L$ denote the number of truncated power iterations used for diffusion approximation.

For the temporal-decay graph diffusion module, the truncated power iteration requires $O(L|E|)$ time complexity for each snapshot. Given a temporal window size $\tau$, the total complexity of temporal diffusion computation is therefore $O(\tau L|E|)$.
For the context-aware subgraph layer, message passing is performed under $C$ contextual environments. Therefore, the aggregation complexity is $O(C|E_s|d)$.
For the global-graph layer, attention-based message passing is conducted on the constructed global graph. Its complexity is $O(|E_g|d)$ when the number of attention heads is fixed.
Overall, the computational complexity of \modelname\ is $O(\tau L|E| + C|E_s|d + |E_g|d)$. 
By controlling the sizes of the sampled subgraphs and the global graph, the temporal-decay sampling strategy keeps the computational cost of \modelname\ competitive with existing dynamic graph anomaly detection methods, while enabling context-aware hierarchical modeling and long-range information propagation.

\section{Experimental Evaluation}
\label{sec:experiment}
In this section, we conduct comprehensive experiments on a variety of benchmark datasets to evaluate the effectiveness of the proposed \modelname~framework. We begin by detailing the experimental setup, followed by a thorough presentation of results, including performance comparisons, ablation studies, and sensitivity analyses.

\subsection{Experimental Setup}

\noindent\textbf{Dataset.}   
We evaluate the performance of our proposed framework on five real-world dynamic graph datasets, as summarized in Table~\ref{tabDatasets}.
(1) \textit{UCI Message}~\cite{opsahl2009clustering} is a communication network collected from an online community at the University of California, Irvine (UCI). Each node represents a user, and each edge denotes a message sent from one user to another.
(2) \textit{Digg}~\cite{de2009social} is a user interaction network obtained from the social news website digg.com. Nodes represent users, and edges indicate reply interactions between users.
(3) \textit{Email-DNC}~\cite{rossi2015network} captures the email exchanges within the 2016 Democratic National Committee (DNC) email leak. Each node corresponds to an individual affiliated with the Democratic Party, and each edge represents an email sent from one person to another.
(4) \textit{Bitcoin-Alpha}~\cite{kumar2016edge} is a trust network derived from the cryptocurrency trading platform btc-alpha.com. Nodes correspond to users, and edges are formed when one user provides a trust rating to another.
(5) \textit{AS-Topology}~\cite{zhang2005collecting} is a dataset of global Internet topology at the autonomous system (AS) level. Each node represents an AS, 
and each edge indicates a connection or routing relationship between two ASes.

\begin{table}[t]
  \footnotesize
  \caption{Descriptive statistics of datasets.}
  \setlength{\tabcolsep}{3.5pt}
  \centering
  \begin{tabular}{lcccc}
      \toprule
       Dataset  & \# Nodes & \# Edges & Avg. Degree & Snapshots \\
    \midrule
       UCI Message & 1,899 & 13,838 & 14.57 &  58 \\
       Digg        & 30,360 & 85,155 & 5.6   & 84 \\
       Email-DNC   & 1,866  & 39,264 & 42.08 & 30 \\
       Bitcoin-Alpha & 3,777 & 24,173 & 12.80 & 35 \\
      AS-Topology & 34,761 & 171,420 & 9.86 & 120 \\
    \bottomrule
  \end{tabular}
  \label{tabDatasets}
\end{table}

Since the original datasets do not provide verified ground-truth edge-level anomaly labels, we follow the widely adopted anomaly injection protocol used in prior dynamic graph anomaly detection studies~\cite{liu2021anomaly, guo2023regraphgan}.
Specifically, for each snapshot $\mathcal{G}^t$, we randomly add $p \times m_t$ anomalous edges by connecting node pairs that are unlinked in the original graph, where $p$ denotes the predefined anomaly ratio and $m_t$ is the number of original edges in $\mathcal{G}^t$. These injected edges serve as controlled proxy anomalies that violate the observed structural and temporal evolution of the graph, enabling reproducible and comparable evaluation across different methods. 
Following the studies~\cite{chen2024fine, guo2023regraphgan}, the timestamps of the injected anomalous edges are sampled from the empirical timestamp distribution of each dataset to preserve the temporal characteristics of the original graph stream.

\noindent\textbf{Baselines.}
We compare \modelname~with twelve anomaly detection baselines, including graph embedding methods (e.g., Node2Vec~\cite{grover2016node2vec}, SpectClustering~\cite{von2007tutorial}, DeepWalk~\cite{perozzi2014deepwalk}, and CLDG~\cite{xu2023cldg}), deep dynamic graph anomaly detection methods (e.g., NetWalk~\cite{yu2018netwalk}, AddGraph~\cite{zheng2019addgraph}, StrGNN~\cite{cai2021structural}, TADDY~\cite{liu2021anomaly}, RegraphGAN~\cite{guo2023regraphgan}, and FALCON~\cite{chen2024fine}), and two recent dynamic graph anomaly detection methods, GeneralDyG~\cite{yang2025generaldyg} and DP-DGAD~\cite{zheng2025dpdgad}.

\begin{itemize}
    \itemsep 0pt 
    
    \item \textit{Node2Vec}~\cite{grover2016node2vec} employs a biased random walk strategy that interpolates between breadth-first and depth-first graph traversal. It learns node embeddings via a Skip-gram architecture to preserve both local and global structural properties of the network.
     
    \item \textit{SpectClustering}~\cite{von2007tutorial} formulates node embedding as a graph partitioning task, optimizing intra-cluster similarity through spectral decomposition of the graph Laplacian. It effectively captures local neighborhood structures.

    \item \textit{DeepWalk}~\cite{perozzi2014deepwalk} performs random walks to generate node sequences, which are then processed by a Skip-gram model to learn embeddings that encode structural patterns in non-attributed graphs.

    \item 
    \textit{CLDG}~\cite{xu2023cldg} extends contrastive learning to dynamic graphs by designing temporal-aware negative sampling strategies and loss functions, enabling the model to capture temporal dependencies and structural variations.

    \item 
    \textit{NetWalk}~\cite{yu2018netwalk} proposes an online anomaly detection framework for dynamic graphs. It combines random walk-based context sampling with autoencoder-based embedding learning, and employs reservoir sampling and clustering for efficient incremental anomaly scoring.

    \item \textit{AddGraph}~\cite{zheng2019addgraph} presents an end-to-end architecture that integrates graph convolutional networks with GRU-enhanced attention mechanisms, capturing both spatial dependencies and temporal dynamics in evolving graphs.

    \item \textit{StrGNN}~\cite{cai2021structural} introduces a structural-temporal graph neural network for edge anomaly detection. It processes $h$-hop ego-subgraphs using a stacked GCN-GRU architecture to learn expressive spatiotemporal edge representations.

    \item 
    \textit{TADDY}~\cite{liu2021anomaly} proposes a unified node encoding framework built upon a dynamic graph transformer. It jointly captures structural roles and temporal behavior by modeling coupled spatiotemporal patterns.

    \item \textit{RegraphGAN}~\cite{guo2023regraphgan} enhances generative adversarial networks with graph encoders to detect dynamic edge anomalies. It introduces graph-aware discriminators to improve the quality of learned edge representations.

    \item 
    \textit{FALCON}~\cite{chen2024fine} proposes a fine-grained temporal sampling module with attention alignment to capture complex temporal dependencies. It incorporates representation regularization to prevent overfitting and improve detection robustness.

    \item GeneralDyG~\cite{yang2025generaldyg} proposes a generalizable anomaly detection method for dynamic graphs, aiming to improve robustness and transferability across evolving graph structures.

    \item DP-DGAD~\cite{zheng2025dpdgad} introduces a generalist dynamic graph anomaly detector with dynamic prototypes, capturing evolving normal and anomalous patterns for cross-domain dynamic graph anomaly detection.

\end{itemize}

\begin{table*}[t]
\scriptsize
\setlength{\tabcolsep}{3.2pt}
\caption{Performance comparison between \modelname{} and baselines on five datasets.}
\centering
\begin{tabular}{lccccccccccccccc}
\toprule
\textbf{Dataset} & \multicolumn{3}{c}{\textbf{UCI Message}} & \multicolumn{3}{c}{\textbf{Digg}} & \multicolumn{3}{c}{\textbf{Email-DNC}} & \multicolumn{3}{c}{\textbf{Bitcoin-Alpha}} & \multicolumn{3}{c}{\textbf{AS-Topology}} \\
\cmidrule(lr){2-4} \cmidrule(lr){5-7} \cmidrule(lr){8-10} \cmidrule(lr){11-13} \cmidrule(lr){14-16}
& 1\% & 5\% & 10\%
& 1\% & 5\% & 10\%
& 1\% & 5\% & 10\%
& 1\% & 5\% & 10\%
& 1\% & 5\% & 10\% \\
\midrule
Node2Vec & 0.7371 & 0.7433 & 0.6960 & 0.7364 & 0.7081 & 0.6508 & 0.7391 & 0.7284 & 0.7103 & 0.6910 & 0.6802 & 0.6785 & 0.6821 & 0.6752 & 0.6668 \\
SpectClustering & 0.6324 & 0.6104 & 0.5794 & 0.5949 & 0.5823 & 0.5591 & 0.8096 & 0.7857 & 0.7759 & 0.7401 & 0.7275 & 0.7167 & 0.6685 & 0.6563 & 0.6498 \\
DeepWalk & 0.7514 & 0.7391 & 0.6979 & 0.7080 & 0.6881 & 0.6396 & 0.7481 & 0.7303 & 0.7197 & 0.6985 & 0.6874 & 0.6874 & 0.6844 & 0.6793 & 0.6682 \\
CLDG & 0.7288 & 0.6791 & 0.6459 & 0.6668 & 0.6345 & 0.5809 & 0.7640 & 0.7053 & 0.7176 & 0.7001 & 0.6824 & 0.6659 & 0.7276 & 0.6469 & 0.5939 \\
\midrule
NetWalk & 0.7758 & 0.7647 & 0.7226 & 0.7563 & 0.7176 & 0.6837 & 0.8105 & 0.8371 & 0.8305 & 0.8385 & 0.8357 & 0.8350 & 0.8018 & 0.8066 & 0.8058 \\
AddGraph & 0.8083 & 0.8090 & 0.7688 & 0.8341 & 0.8470 & 0.8369 & 0.8393 & 0.8627 & 0.8773 & 0.8665 & 0.8403 & 0.8498 & 0.8080 & 0.8004 & 0.7926 \\
StrGNN & 0.8179 & 0.8252 & 0.7959 & 0.8162 & 0.8254 & 0.8272 & 0.8775 & 0.9103 & 0.9080 & 0.8574 & 0.8667 & 0.8627 & 0.8553 & 0.8352 & 0.8271 \\
TADDY & 0.8912 & 0.8398 & 0.8370 & 0.8617 & 0.8545 & 0.8440 & 0.9348 & 0.9257 & 0.9210 & 0.9451 & 0.9341 & 0.9423 & 0.8953 & 0.8952 & 0.8934 \\
RegraphGAN & 0.8319 & 0.8531 & 0.8665 & 0.8831 & 0.8924 & 0.8952 & 0.9382 & 0.9412 & 0.9460 & 0.9540 & 0.9600 & 0.9650 & 0.9008 & 0.9052 & 0.9112 \\
FALCON & 0.9283 & 0.9232 & 0.9200 & 0.9101 & 0.8932 & 0.8808 & 0.9352 & 0.9382 & 0.9255 & 0.9520 & 0.9525 & 0.9575 & 0.9458 & 0.9406 & 0.9379 \\
GeneralDyG & 0.9187 & 0.9135 & 0.9092 & 0.9046 & 0.8951 & 0.8874 & 0.9435 & 0.9418 & 0.9369 & 0.9548 & 0.9572 & 0.9610 & 0.9387 & 0.9349 & 0.9296\\
DP-DGAD & 0.9248 & 0.9197 & 0.9146 & 0.9142 & 0.9036 & 0.8968 & 0.9476 & 0.9452 & 0.9411 & 0.9576 & 0.9609 & 0.9635 & 0.9467 & 0.9431 & 0.9368 \\
\midrule
\modelname & \textbf{0.9327} & \textbf{0.9316} & \textbf{0.9285}
& \textbf{0.9283} & \textbf{0.9129} & \textbf{0.9107}
& \textbf{0.9517} & \textbf{0.9487} & \textbf{0.9462}
& \textbf{0.9603} & \textbf{0.9645} & \textbf{0.9671}
& \textbf{0.9513} & \textbf{0.9498} & \textbf{0.9428} \\
\bottomrule
\end{tabular}
\label{tabDetectResults}
\end{table*}

\noindent\textbf{Parameter Settings.}
In our experiments, the long-term time window $\tau$ is set to 14 for Digg and AS-Topology and 16 for others, and the short-term time window $\omega$ is set to 4. For each dataset, the number of GNN layers used in subgraph encoding is fixed at 2.
The number of attention heads is set to 6 across all datasets. The number of latent environments $C$ is set to $5$ for all datasets. A relatively small $C$ may fail to capture sufficient contextual diversity, whereas an excessively large $C$ may introduce redundant contextual information and increase optimization difficulty. Therefore, $C=5$ provides a good trade-off between detection accuracy and computational cost.
The model is trained for 200 epochs using the AdamW optimizer~\cite{zhou2024adamw} with an initial learning rate of $1 \times 10^{-3}$.
The weight decay is set to $5 \times 10^{-4}$. The embedding dimension is set to $128$, and the dropout rate is set to $0.5$. All experiments are implemented in PyTorch and conducted on a server equipped with an NVIDIA RTX 4090 GPU. For PPR approximation, the number of truncated power iterations $L$ is set to $20$.
For performance evaluation, we adopt the Area Under the Receiver Operating Characteristic Curve (AUC-ROC) as the primary metric. A higher AUC value, ranging from 0 to 1, indicates better anomaly detection capability.

\subsection{Anomaly Detection Results}

We conduct a comprehensive evaluation of the proposed \modelname~against twelve representative baseline methods across five dynamic graph datasets. Table~\ref{tabDetectResults} reports the mean AUC scores over five independent runs with different random seeds under varying anomaly injection ratios (1\%, 5\%, and 10\%). Several key observations can be drawn from these results.

First, \modelname~achieves consistently strong mean AUC scores across different experimental settings, demonstrating generally superior performance over the baselines. This performance is mainly attributed to the temporal-decay-based global graph construction, which enables effective long-range information propagation to capture long-term evolutionary patterns. In addition, the fusion of short- and long-term temporal dependencies allows the model to learn comprehensive edge representations that jointly encode structural and temporal cues. Second, deep learning-based methods generally outperform traditional graph embedding approaches, underscoring the importance of leveraging historical temporal information for anomaly detection in dynamic graphs. Among these methods, recent dynamic graph anomaly detection models, such as RegraphGAN, FALCON, GeneralDyG, and DP-DGAD, show stronger performance than earlier baselines because they are better able to capture temporal structural evolution. Nevertheless, \modelname~still obtains better overall performance, indicating the effectiveness of jointly modeling temporal-decay diffusion, context-aware aggregation, and learnable gated fusion. Third, among deep learning-based baselines, methods such as NetWalk, AddGraph, and StrGNN exhibit relatively weaker performance, likely due to their limited ability to aggregate and exploit temporal dependencies effectively.

Furthermore, we analyze the standard deviations of \modelname~over five independent runs and conduct Wilcoxon signed-rank tests against the strongest recent baselines. The results show that \modelname~maintains small variations across repeated runs and achieves statistically significant improvements at the 0.05 level in most settings, while showing comparable performance in the remaining cases with marginal AUC differences. In addition, we conduct a runtime analysis to evaluate computational efficiency, and the results show that \modelname~achieves competitive training efficiency compared with strong baselines. 
These results indicate that the advantage of \modelname\ mainly comes from its joint modeling of multi-scale temporal evidence. Compared with baselines based on snapshot-wise encoding or uniform temporal aggregation, \modelname\ preserves useful long-range historical connectivity through the temporal-decay-based compact global graph, captures short-term cross-snapshot evolution through context-aware aggregation, and integrates complementary temporal cues through gated fusion. This suggests that selecting temporally relevant historical evidence and combining it with short-term structural evolution is important for robust edge-level anomaly detection in dynamic graphs.

\begin{figure}[t]
  \centering
  \includegraphics[width=0.6\linewidth]{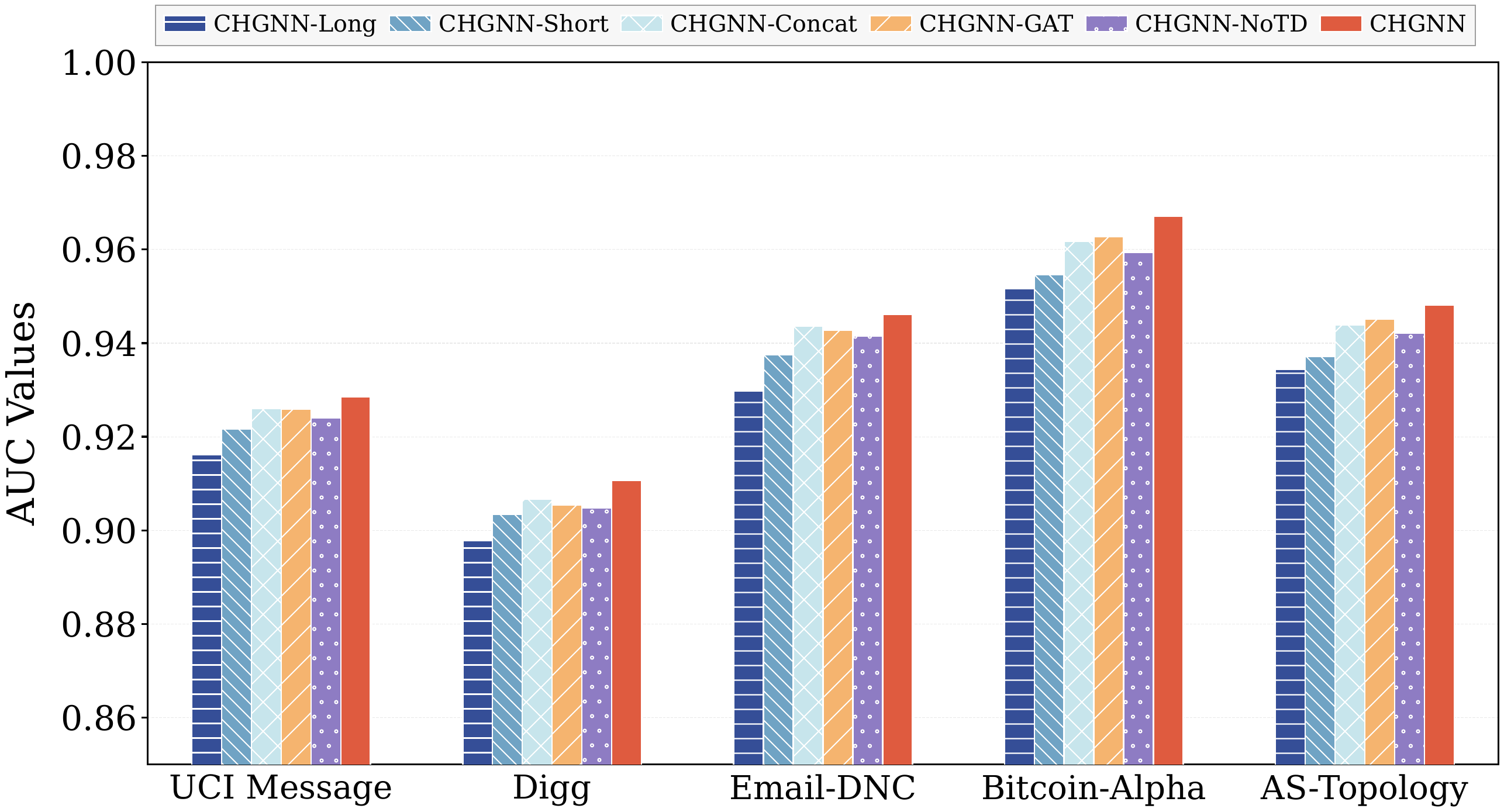}
  \caption{Ablation study results on five datasets.}
  \label{figAblation}
\end{figure}

\subsection{Ablation Study}
We perform an ablation study to investigate the contribution of key components in the \modelname~framework. 
Concretely, we evaluate the following variants: 
(1) \textit{\modelname-Long}: Only long-term embeddings are considered for representation learning, while short-term embeddings are ignored. 
(2) \textit{\modelname-Short}: Only short-term embeddings are used, excluding long-term temporal information. 
(3) \textit{\modelname-Concat}: 
Replaces the learnable gated fusion mechanism with simple concatenation for integrating long- and short-term representations.
(4) \textit{\modelname-GAT}: Replaces the context-aware hierarchical GNN with a standard graph attention network (GAT)~\cite{velickovic2017graph} for message propagation on the global graph. 
(5) \textit{\modelname-NoTD}: Removes the temporal-decay mechanism from the graph diffusion module and assigns uniform importance to historical snapshots during subgraph sampling.
The results of the full model and its ablated variants are reported in Figure~\ref{figAblation}.

These ablation results reveal several key insights about \modelname's design. 
First, the performance degradation of \textit{\modelname-Long} and \textit{\modelname-Short} demonstrates that short-term contextual interactions and long-term temporal dependencies are both indispensable for dynamic graph anomaly detection. 
Using only one type of temporal information leads to incomplete edge representations, because some anomalies are reflected by abrupt local changes, whereas others require long-range behavioral evidence. 
Second, \textit{\modelname-Concat} performs worse than the full model, indicating that the proposed learnable gated fusion mechanism is more effective than a fixed concatenation strategy. This suggests that learning dimension-wise fusion preferences helps combine complementary short- and long-term information.
Third, the performance drop of \textit{\modelname-GAT} verifies the benefit of the context-aware hierarchical aggregation design, which explicitly models cross-snapshot contextual interactions rather than relying only on standard attention-based propagation. 
Finally, \textit{\modelname-NoTD} consistently underperforms the full model, highlighting the importance of temporal-decay graph diffusion. 
By downweighting distant snapshots while retaining useful long-range cues, the proposed strategy reduces the influence of less relevant or semantically drifted historical interactions and produces more robust edge representations.
These findings confirm the complementary contributions of temporal-decay diffusion, context-aware hierarchical aggregation, and learnable gated fusion to the performance of \modelname.

\subsection{Sensitivity Analysis}

In this section, we investigate the effects of the number of subgraph and global-graph layers, the number of contextual environments, and the lengths of the short- and long-term history windows on~\modelname.

\begin{figure}[t]
  \centering
  \includegraphics[width=1\linewidth]{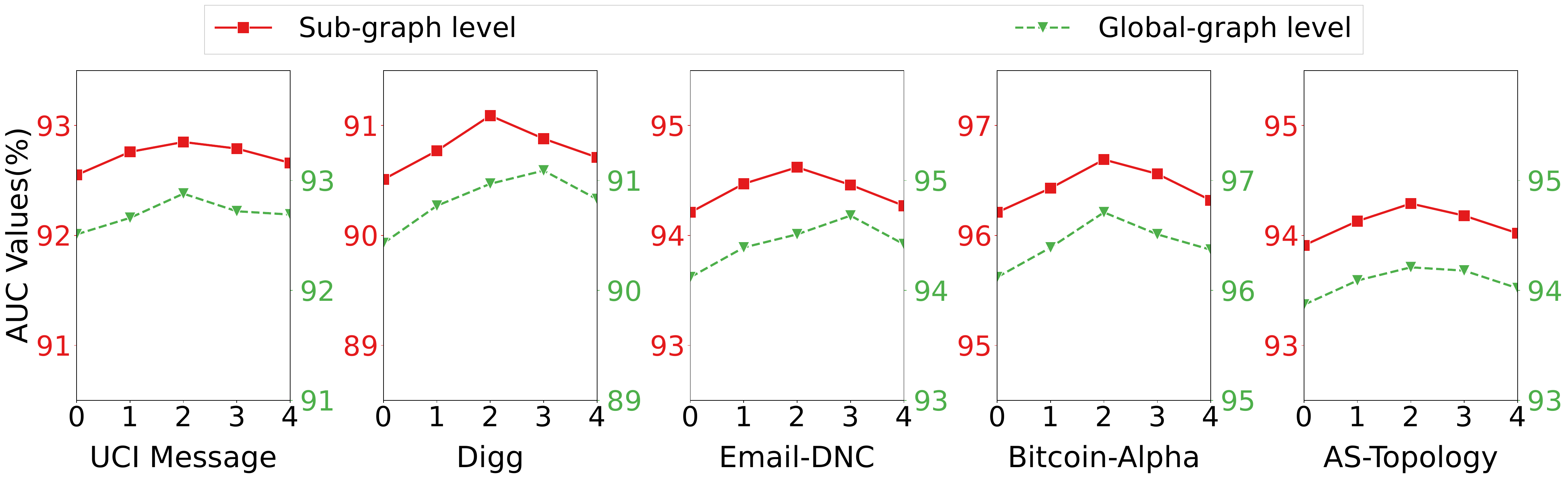}
  \caption{Performance of \modelname~with different layer numbers at each level.}
  \label{fig:param1}
\end{figure}

\begin{figure}[t]
  \centering
  \includegraphics[width=0.45\linewidth]{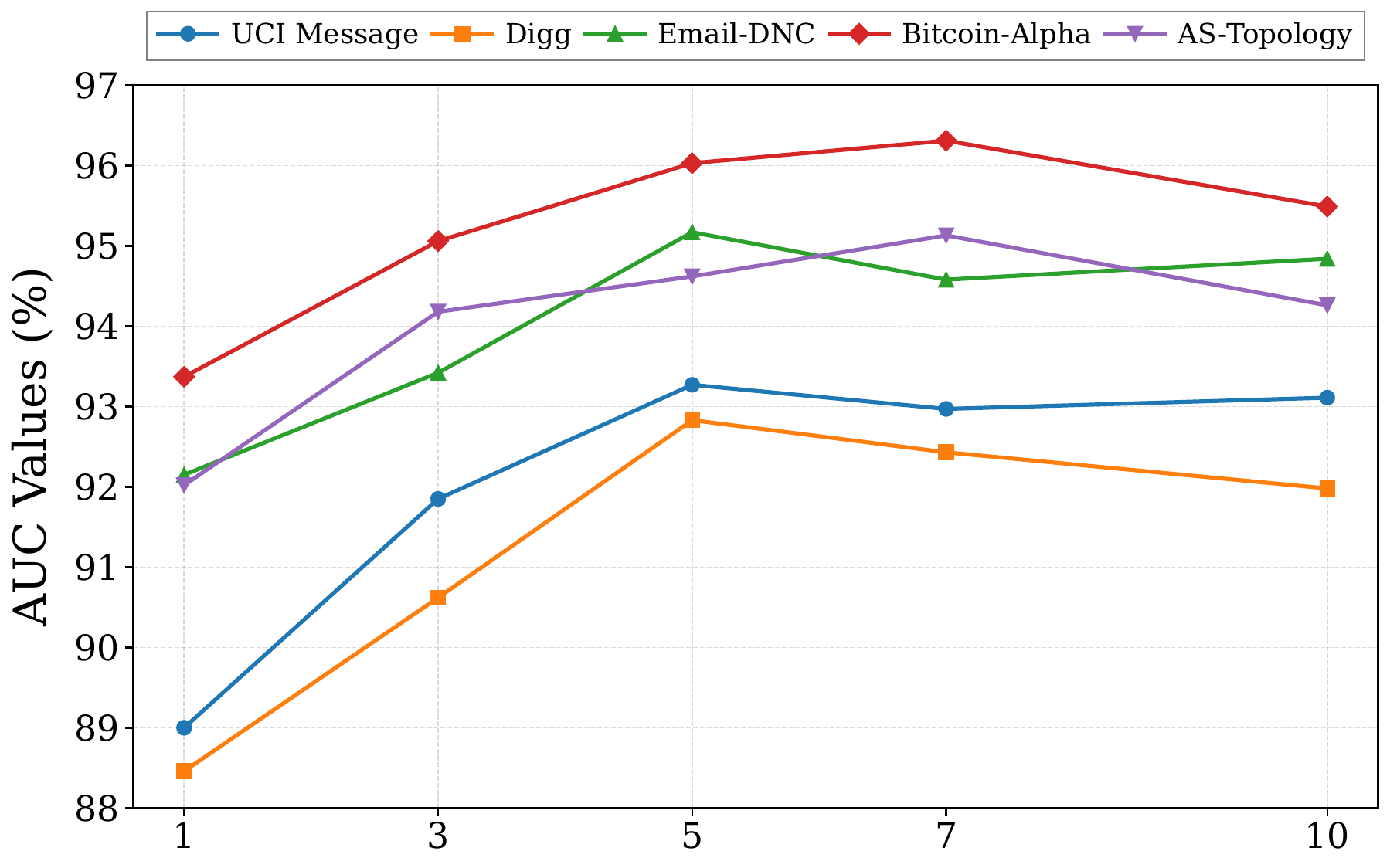}
  \caption{Performance of \modelname\ with different numbers of contextual environments $C$.}
  \label{fig:ParamC}
\end{figure}

\noindent\textbf{Effect of the Number of \modelname\ Layers.}
To assess the impact of the subgraph layer number $\mu$ and the global-graph layer number $\beta$ in the~\modelname, we conduct experiments using various layer configurations, with $\mu$ and $\beta$ ranging from $\{0, 1, 2, 3, 4\}$. As seen in Figure~\ref{fig:param1}, increasing the number of layers at either level generally improves anomaly detection performance. At the subgraph level, performance peaks when $\mu=2$ across all datasets. Although performance may degrade with additional layers, it consistently outperforms the setting where $\mu=0$, likely due to the incorporation of higher-order neighbor information at each timestamp. For the global-graph level, the optimal $\beta$ varies by dataset. Similarly, while further increases in $\beta$ may lead to performance drops, the results remain better than with $\beta=0$, likely owing to enhanced cross-temporal message passing among nodes. However, stacking too many layers can cause performance to decline, possibly due to over-smoothing~\cite{li2018deeper}.

\noindent\textbf{Effect of the Number of Contextual Environments.}
To analyze the sensitivity to contextual environments, we vary $C$ in $\{1, 3, 5, 7, 10\}$ on five datasets, with results shown in Figure~\ref{fig:ParamC}. The AUC values generally increase as $C$ grows from 1 to 5, indicating that more contextual environments help capture richer short-term temporal evolution patterns. When $C$ further increases to 7 or 10, the performance becomes stable or slightly fluctuates, suggesting that excessive contexts may introduce redundant information and make optimization more difficult. Since the computational cost of the context-aware subgraph layer also increases with $C$, we set $C=5$ for all datasets as a practical trade-off between detection accuracy and efficiency.

\begin{figure*}[t]
  \centering
  \includegraphics[width=1.05\linewidth]{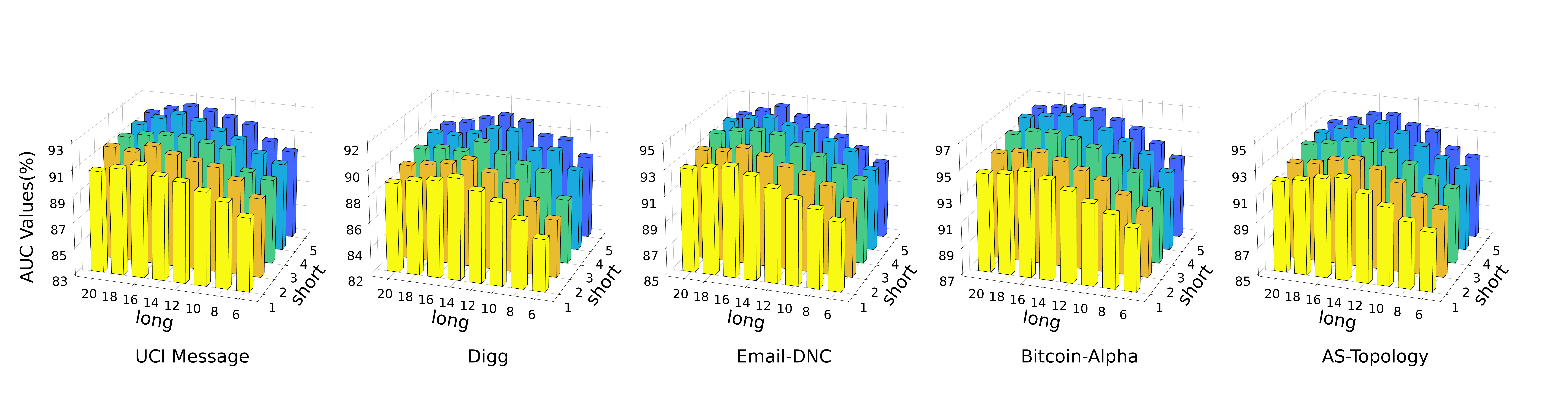}
  \caption{Performance of \modelname~with different lengths of long-term and short-term history.}
  \label{fig:param2}
\end{figure*}

\noindent\textbf{Effect of Long- and Short-Term History.}
To further investigate the impact of the length of long- and short-term time windows on performance, we conduct experiments using varying lengths of historical information across different datasets. Specifically, the length of the long-term history ranges from 6 to 20, while the short-term history ranges from 1 to 5. 
The results are shown in Figure~\ref{fig:param2}. We observe that as the length of the long-term time window increases, the AUC value gradually improves and stabilizes after a length of 16 for UCI Message, Email-DNC and Bitcoin-Alpha, and 14 for Digg and AS-Topology. This is likely caused by excessively long historical information introducing additional noise. For the short-term history, performance improves with increased length, but further increasing the length does not yield additional gains. This may be attributed to the limitations of the GRU network in modeling longer sequences.

\section{Conclusion}
\label{sec:conclusion}

In this paper, we proposed \modelname, a context-aware hierarchical graph neural network for edge-level anomaly detection in dynamic graphs.
The main contributions of \modelname\ are threefold: a temporal-decay-based global graph construction strategy for modeling long-term historical evidence, a context-aware hierarchical aggregation mechanism for capturing short-term structural evolution, and a gated fusion module for integrating complementary temporal signals.
To capture long-range dependencies while maintaining computational efficiency, we designed a temporal-decay-based global graph construction strategy that adaptively samples nodes according to their temporal proximity.
This strategy enables effective cross-snapshot message propagation over the global graph while reducing computational overhead and suppressing less relevant historical information.
Furthermore, we developed a context-aware hierarchical aggregation mechanism that treats adjacent snapshots as contextual environments, thereby enhancing the modeling of short-term structural evolution.
Extensive experiments on five benchmark datasets demonstrate that \modelname\ achieves generally superior or competitive performance compared with existing methods, confirming the effectiveness of jointly integrating temporal-decay diffusion, hierarchical aggregation, and gated fusion for robust dynamic graph anomaly detection.

Despite the strong performance of \modelname\ across multiple benchmark datasets, several limitations remain.
First, the current framework relies on manually predefined temporal window sizes and numbers of contextual environments, which may require dataset-specific tuning.
Second, although the hierarchical aggregation mechanism effectively captures cross-temporal dependencies, stacking deeper graph layers may still lead to over-smoothing.
Third, the current mean-pooling strategy may not fully preserve the fine-grained structural characteristics of target edges.
These limitations suggest several directions for future research.
In future work, we will explore more expressive pooling mechanisms to better preserve target-edge structural information, investigate adaptive selection of temporal windows and contextual environments, and develop more efficient context-aware aggregation strategies for large-scale dynamic graphs.

\section*{Acknowledgments}
This work was supported by the National Natural Science Foundation of China under Grant 62176043, the National Key Laboratory of space datum Fund Project under grant SKLSD2025-ZZ-14, the Key Research and Development Program of Henan Province under Grant 251111211300, and the Central Guidance Funds for Local Science and Technology Development in Henan Province under Grant Z20231811005.







\bibliographystyle{elsarticle-num} 
\bibliography{sample-base}






\end{document}